\documentclass[runningheads]{llncs}

\usepackage[T1]{fontenc}
\usepackage{newtxtext}
\usepackage{amsmath}
\usepackage[varvw]{newtxmath}
\usepackage{cite}
\usepackage{booktabs,array}
\usepackage{graphicx}
\usepackage[hidelinks]{hyperref}
\def\BibTeX{{\rm B\kern-.05em{\sc i\kern-.025em b}\kern-.08em
    T\kern-.1667em\lower.7ex\hbox{E}\kern-.125emX}}

\begin{document}

\title{CHARMED: Coordinating Harnesses and Agentic Retrieval for Medication Recommendation}
\titlerunning{CHARMED}
\author{Kyungkeon Chung \and Hyejin Lee \and Junyoung Park}
\authorrunning{K. Chung et al.}
\institute{UX Factory, Inc., Seongnam-si, South Korea\\
\email{kunnyjung@uxf.ai, hyejin@uxf.ai, junyoung@uxf.ai}}
\maketitle

\begingroup
\setlength{\emergencystretch}{1em}
\begin{abstract}
Agentic medication recommendation with small language models requires system support to execute actions reliably and use evidence effectively.
We develop CHARMED, an EHR-based pipeline
combining small-model planning and selection
with deterministic execution control and
candidate compression.
On MIMIC-IV, the strong harness raises Qwen3-1.7B
candidate recall from 0.9105 to 0.9565 and reduces invalid-action terminations
from 243 to zero. Direct recovery outperforms retries and duplicate blocking in retrieval. The strong harness also improves final medication-selection F1 over the minimal harness.
Top-30 compression reduces mean selector input
length by 63.0\% but lowers candidate recall
from 0.9565 to 0.8042.
Deterministic planning offers lower latency and
the highest candidate recall before compression,
yet this advantage does not persist after
compression or yield the highest final F1.
With fixed evidence from the strong-harness
planner, a Qwen3-1.7B selector improves
admission-averaged F1 from 0.4465 after
supervised fine-tuning (SFT) to 0.4931 after
group relative policy optimization (GRPO). 
MIMIC-III evaluation shows similar patterns.
The results show how deterministic execution control, evidence compression, and task-specific post-training can support agentic medication recommendation with small language models.
Effective system design requires accounting for model capabilities and failure patterns.
\end{abstract}
\endgroup

\section{Introduction}\label{sec:intro}

Medication recommendation is a multilabel prediction
task in electronic health record (EHR)-based clinical
decision support.
Patient-data governance and institutional control
motivate locally deployed language models, although
such deployment requires computational resources
and technical expertise~\cite{clinicaldeployment}.
We therefore investigate small language models for clinical applications where memory and inference costs matter.

Retrieval-augmented approaches support medication
prediction using clinical and prescription
records~\cite{treatrag,armed}.
Interleaving reasoning and retrieval allows
subsequent searches to be guided by previously
retrieved evidence~\cite{ircot}.
However, a small model's ability to propose searches
does not ensure reliable execution or effective
use of the resulting evidence.
Planners may produce invalid actions or repeat
searches, while accumulating more evidence increases
the burden on the final medication selector.
Execution-level validation and feedback can improve
agent performance~\cite{sweagent}, but their
effectiveness depends on the model and harness
configuration~\cite{harnessdesign}.

We examine which decisions should be delegated to a small language model and which responsibilities should be handled explicitly by the surrounding system.
A small planner may propose useful retrieval actions
yet fail to recover from its own execution errors.
A small selector may also struggle to use additional evidence effectively.
We investigate this question through
\textbf{CHARMED}, an EHR-based medication
recommendation pipeline combining small-model
planning and selection with deterministic
execution control and evidence compression.
\footnote{Code is available at
\url{https://anonymous.4open.science/r/CHARMED-532A/}.}

Our main contributions are:
\begin{itemize}
    \item We develop CHARMED, a pipeline that
    separates LLM-based retrieval decisions from
    deterministic execution control and evidence
    management, with a small post-trained model
    performing final medication selection.

    \item We show that deterministic action recovery
    improves retrieval more effectively than retries
    or duplicate blocking for a small LLM planner,
    and that the strong harness also improves
    final medication selection.

    \item We demonstrate how evidence compression
    and task-specific post-training enable effective
    evidence use by a small medication selector,
    reducing input and memory burden and improving
    selection through supervised fine-tuning (SFT)
    followed by group relative policy optimization
    (GRPO).
    
\end{itemize}

\section{Related Work}\label{sec:related}

TreatRAG~\cite{treatrag} retrieves similar EHR cases,
while PACE-RAG~\cite{pacerag} uses patient-specific
clinical features to guide retrieval and prescription
refinement.
ARMED~\cite{armed} combines adaptive retrieval with
relevant patient history.
SafeRx-Agent~\cite{saferx} combines external clinical
knowledge with multi-agent coordination and safety
verification for medication recommendation.
For post-training, FLAME~\cite{flame} uses step-wise
GRPO to refine medication sets, and
MediRec~\cite{medirec} applies SFT with distilled
clinical reasoning followed by GRPO.

Beyond clinical applications, IRCoT~\cite{ircot}
interleaves reasoning and retrieval so that intermediate
results guide subsequent searches.
Search-R1~\cite{searchr1} trains LLMs to interleave
reasoning and search through reinforcement learning.
SWE-agent~\cite{sweagent} investigates how agent-computer
interfaces affect coding performance, while
Ben Sghaier et al.~\cite{harness} examine harness changes
with the language model held fixed.
CHARMED examines how execution control affects retrieval
reliability and how evidence compression and selector
post-training affect medication selection with small
language models.

\section{System Overview and Evaluation Setup}\label{sec:setup}

\begin{figure}[!t]
    \centering
    \includegraphics[width=0.98\textwidth]
        {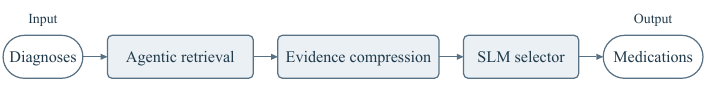}
    \caption{Overall workflow of CHARMED.}
    \label{fig:overall_workflow}
\end{figure}

CHARMED retrieves evidence based on the patient's diagnoses
(Fig.~\ref{fig:overall_workflow}).
The evidence is then compressed and passed to a small
language model (SLM) selector to predict the medication set.

\subsection{Dataset and Data Splits}

We use de-identified MIMIC-IV v3.1 EHRs~\cite{mimic4},
accessed through PhysioNet~\cite{physionet2000}
after completing the required training, credentialing,
and data use agreement. Inputs are ICD diagnosis names;
prescriptions are mapped to ATC Level 3 classes~\cite{atc}
using RxNorm~\cite{rxnorm} and RxClass~\cite{rxclass}.
After excluding admissions without diagnoses or mapped
medications, we split 462,084 admissions into a retrieval
corpus of 461,084 admissions and a patient-disjoint test
set of 1,000 admissions from 376 patients. All 248 test
medication classes occur in the retrieval corpus.

The candidate-ranking, SFT, and GRPO cohorts
each contain 1,000 admissions drawn from
the retrieval corpus.
They are mutually patient-disjoint and disjoint from
the test set. During training, similar-case retrieval
excludes records from the same patient.
Training details appear in Section~\ref{sec:selector}.

\subsection{Task, Retrieval, and Evaluation}

We reconstruct recorded ATC Level 3 medication sets
from diagnoses and retrieved evidence through multilabel
prediction. Evidence comes from similar-patient records
and the current patient's prior visits via separate paths.
Medication candidates are deduplicated and ranked, and at most 30 distinct classes are passed to the selector.

Similar-patient retrieval uses all-MiniLM-L6-v2
embeddings~\cite{allminilm} and an
ms-marco-MiniLM-L6-v2 cross-encoder~\cite{msmarco_crossencoder}.
Medication candidates and accumulated evidence persist
across retrieval steps, separately from bounded case memory.
When retrieving the same patient's prior visits,
a shared deterministic rule selects visits
by diagnosis-keyword Jaccard similarity,
favoring recent visits in ties.
Only visits preceding the current admission
are eligible.

Precision, recall, and F1 are computed against recorded
ATC Level 3 medication sets and averaged across admissions.
Parsing or schema failures remain in the evaluation as
empty predictions with all three metrics set to zero.
Retrieval metrics treat medication candidates
collected from retrieved evidence as predictions,
evaluated both before and after top-30 selection. 
We also estimate 95\% confidence intervals for key differences
using 10,000 paired patient-cluster bootstrap replicates,
resampling patients with all their admissions.

\section{Harness Effects Depend on the Planner}\label{sec:harness}

For agentic retrieval, we compare harness
configurations across planner sizes, analyze
execution-control mechanisms, and evaluate
a deterministic planner that uses fixed rules
instead of an LLM.

\subsection{Planner and Harness Configurations}

After each action, the agent updates a structured state containing the patient's current diagnoses, retrieved evidence, the number of retrieved hits for each diagnosis, prior-visit information, and the agent's action history.
The harness summarizes this state using fixed
rules, including previous searches,
patient-history lookup status, and medication
candidates, and identifies diagnoses eligible
for further retrieval.
The planner receives this compact summary rather
than detailed records, together with the patient's
complete diagnosis list and currently allowed actions.

\begin{figure}[!t]
    \centering
    \includegraphics[width=0.98\textwidth]{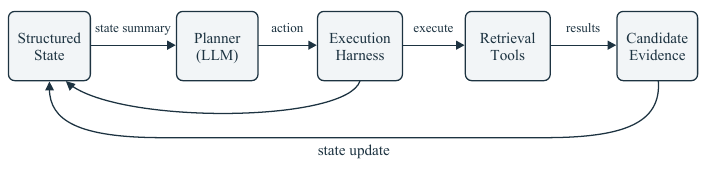}
    \caption{Agentic retrieval loop in CHARMED.
    The planner proposes actions from a structured
    state summary, while the harness controls
    execution and updates the state with
    retrieved evidence.}
    \label{fig:agent_loop}
\end{figure}

The system prompt specifies action definitions
and the required output format.
Based on the current state, the planner selects
one of four actions: full-case search using all
of the patient's diagnoses, focused search
targeting one or more diagnoses, same-patient
history lookup, or termination.
The selected action is not executed directly;
the harness first validates it, then executes
it if permitted and updates the state (Fig.~\ref{fig:agent_loop}).

Minimal terminates retrieval when a planner
proposal cannot be parsed or fails validation
of the action or its required query,
retaining collected candidates.
In contrast, strong replaces an invalid action
with the first currently allowed action in a
fixed order: full-case search, patient-history
lookup, termination, then focused search.

For focused searches, strong identifies diagnoses
with fewer than three retrieved hits and no prior
focused search as eligible for additional retrieval.
When eligible diagnoses remain, queries that
repeat a previous focused search or target none of the eligible diagnoses 
are redirected to an eligible diagnosis.
If no search has executed by the end of the
loop, strong performs a full-case search.
All corrections follow deterministic rules
without requesting LLM-based self-correction.

\subsection{Harness Effects Across Planner Models}

\begin{table}[t]
\centering\small
\caption{Retrieval performance on all retrieved
medication candidates from MIMIC-IV across
planner sizes and harness configurations.
Searches and Seconds are per-admission means.
Dup.: duplicate executed queries;
Invalid: invalid actions, including recovered ones;
Terminated: admissions terminated due to errors.}
\label{tab:planners}
\setlength{\tabcolsep}{2pt}
\begin{tabular}{llrrrrrrr}\toprule
Planner & Harness & Recall & F1 & Searches & Dup. & Invalid & Terminated & Seconds\\\midrule
Qwen3-1.7B & Minimal & .91052 & \textbf{.27933} & 4.595 & 1,552 & 243 & 243 & 1.343\\
Qwen3-1.7B & Strong & \textbf{.95646} & .23758 & 3.958 & 4 & 230 & 0 & \textbf{1.163}\\
Qwen3-4B & Minimal & .94526 & .26180 & 2.018 & 0 & 6 & 6 & 1.320\\
Qwen3-4B & Strong & .94515 & .26165 & 2.020 & 0 & 6 & 0 & 1.291\\
Qwen3-8B & Minimal & .94962 & .23331 & 4.755 & 3 & 0 & 0 & 2.865\\
Qwen3-8B & Strong & .94956 & .23344 & 4.742 & 2 & 0 & 0 & 2.844\\\bottomrule
\end{tabular}
\end{table}

We compare Qwen3-1.7B, 4B, and 8B~\cite{qwen3}
served through Ollama under both
harnesses (Table~\ref{tab:planners}), keeping
all other settings identical.
Each admission allows at most 12 searches
and 20 action steps.
Latency is measured on the same workstation
with an AMD Ryzen 7 9800X3D CPU and an NVIDIA
GeForce RTX 5080 GPU (16 GB VRAM).

The largest improvement occurs with Qwen3-1.7B.
Strong increases recall from 0.91052 to 0.95646
(95\% CI for the gain: [3.629, 5.656] percentage
points), eliminates 243 invalid-action terminations,
and reduces duplicate searches from 1,552 to four
while requiring fewer searches.

Trace analysis of Qwen3-1.7B with strong shows
that 679 of 2,958 focused searches (23.0\%)
were redirected.
Of these, 67 retrieved at least one previously
missing ground-truth medication class.
In one illustrative admission, the planner
targeted migraine despite 13 existing hits,
while two other diagnoses had none.
Strong redirected searches to these undercovered
diagnoses, retrieving two additional ground-truth
classes. Strong achieved the same candidate recall
as minimal (0.94118), but required only
three searches instead of seven.

For 4B and 8B, recall remains nearly unchanged.
Nevertheless, strong eliminates six error
terminations for 4B, whereas 8B has none under
either harness. Depending on the planner's failure patterns, reliability may improve without a gain in recall.

Under strong, 1.7B has the highest observed recall
and lowest mean latency, while 4B uses fewer
searches and achieves higher candidate F1 than 8B.
Larger planners therefore do not consistently
improve retrieval performance or efficiency.
Based on these results, CHARMED uses the 1.7B strong-harness planner
to balance retrieval latency and selection quality.

\subsection{Execution-Control Ablation}
\begin{table}[tb]
\centering
\small
\caption{Harness ablations and deterministic planning
on MIMIC-IV.
LLM planners use Qwen3-1.7B.
Full/Top-30: candidate recall before/after
heuristic top-30 selection.
F1 and mean candidate count $|C|$ use all
retrieved medication candidates.
Searches and Sec.: mean searches and retrieval
time per admission.}
\label{tab:components}
\setlength{\tabcolsep}{3pt}
\begin{tabular}{lrrrrrr}
\toprule
Condition & Full & Top-30 & F1 & $|C|$ & Searches & Sec.\\
\midrule
Minimal
& .91052 & .76910 & .27933 & 77.11 & 4.595 & 1.343\\
Retry
& .91605 & .77305 & .27657 & 77.77 & 4.634 & 1.899\\
Duplicate block 
& .90397 & .78090 & .28910 & 72.06 & 2.266 & 1.554\\
Recovery-only
& .95583 & .79573 & .24101 & 86.83 & 5.309 & 1.548\\
Strong
& .95646 & \textbf{.80419} & .23758
& 88.61 & 3.958 & 1.163\\
\midrule
Deterministic
& \textbf{.96334} & .79788 & .22216
& 97.05 & 6.518 & .299\\
\bottomrule
\end{tabular}
\end{table}

We ablate CHARMED's execution controls using
Qwen3-1.7B minimal as the baseline
(Table~\ref{tab:components}).
Retry asks the LLM to generate a new action
using error feedback. Duplicate blocking rejects
repeated focused searches without replacement,
while recovery-only deterministically replaces
invalid actions with executable ones.
Retries and rejected actions also count
toward the 20-step limit.

Retry slightly improves recall but leaves
152 error terminations because the planner
continues to propose invalid actions, requiring
additional LLM calls without executing retrieval.
Duplicate blocking reduces recall despite fewer
executed searches, as repeatedly rejected proposals
count toward the 20-step limit without collecting
additional evidence. Both interventions increase
latency relative to minimal.

Recovery-only eliminates error terminations
and exceeds retry in recall by 0.03978
(95\% CI [0.03105, 0.04967]).
Strong achieves similar recall with fewer
searches and planner calls.
Its recall gain over recovery-only is 0.00063
(95\% CI [$-0.00079$, 0.00218]).
Unlike recovery-only, which repairs invalid
actions, strong also redirects executable
focused searches when their queries are
duplicated or target none of the eligible
undercovered diagnoses. These additional controls may improve efficiency.

These findings suggest that deterministic recovery
improves execution reliability and accounts for
most of the recall gain, while additional harness
controls reduce execution overhead.
When small planners repeatedly produce invalid
actions, direct recovery can be more effective
than requesting retries or blocking actions.
Harness design should therefore support recovery from failures so that agents can continue execution.

\subsection{Is an LLM Planner Necessary?}

We evaluate a deterministic planner with the same
retrieval tools and execution constraints as strong.
It searches all diagnoses, checks available history,
then prioritizes eligible diagnoses with the fewest
retrieved hits. Retrieval ends when no eligible diagnoses remain.

The deterministic planner achieves the highest
candidate recall (0.96334), exceeding 1.7B strong
by 0.688 percentage points
(95\% CI [0.458, 0.949]), with lower latency.
However, it performs more searches and collects
more candidates, yielding the lowest candidate F1.
Its coverage-driven rules do not explicitly assess
whether additional searches benefit downstream
candidate selection.

These results show that a rule-based planner can achieve competitive retrieval performance with low latency without using an LLM.
The choice of planning strategy should therefore account for application requirements and its effects on retrieval, candidate compression, and final selection.

\section{Evidence Compression and Medication Selection}
\label{sec:selector}

Better evidence collection does not automatically produce better recommendations.
We compare methods for retaining up to 30 medication candidates and for selecting the final medication set from the retrieved evidence.

\subsection{Evidence Compression}

Long retrieval contexts increase computational
demands and may hinder evidence use~\cite{lostmiddle}.
On MIMIC-IV, top-30 compression reduces mean
selector input length by 63.0\%.
For the longest input, peak allocated GPU memory
falls from 7.72 to 2.62 GiB during NF4/BF16
inference on an RTX 5080.

CHARMED retains at most 30 medication classes,
ranked lexicographically by history frequency,
supporting case count, maximum retrieval relevance,
supporting query count, total occurrence count,
and weighted evidence score.
For comparison, we train ModernBERT and BioClinical
ModernBERT~\cite{modernbert,bioclinical} to score
each medication candidate individually using
the patient's diagnoses and candidate-specific
retrieval statistics and case evidence.
Candidates are ranked by these scores.
Both models use 796 training and 200 validation
patients, selecting the model with the highest
validation top-30 recall.
All methods rank the same saved candidate pools.

\begin{table}[tb]
\centering
\small
\caption{Top-30 candidate recall across planner,
harness, and ranking configurations.
MB: ModernBERT; BC: BioClinical ModernBERT.}
\label{tab:ranking}
\setlength{\tabcolsep}{3pt}
\begin{tabular}{llrrr}
\toprule
Planner & Harness & Heuristic & MB & BC \\
\midrule
Qwen3-1.7B & Minimal & .76910 & .71881 & .72963 \\
Qwen3-1.7B & Strong & .80419 & .76876 & .77690 \\
Qwen3-4B & Minimal & .81401 & \textbf{.77374} & .77823 \\
Qwen3-4B & Strong & \textbf{.81407} & .77355 & \textbf{.77855} \\
Qwen3-8B & Minimal & .77081 & .76086 & .76281 \\
Qwen3-8B & Strong & .77159 & .76117 & .76255 \\
\midrule
Deterministic & -- & .79788 & .75945 & .77054 \\
\bottomrule
\end{tabular}
\end{table}

Heuristic ranking achieves the highest top-30
recall across the evaluated configurations
(Table~\ref{tab:ranking}) and is used for selection.
Compression reduces input burden but lowers candidate recall for CHARMED's planner from 0.95646 to 0.80419.
Despite achieving the highest recall before
compression, deterministic planning yields lower
top-30 recall than 1.7B strong and 4B strong
across all ranking methods.
Thus, broader retrieval coverage does not necessarily improve candidate retention under a fixed top-30 limit.

\subsection{Selector Input and Training}

CHARMED uses a Qwen3-1.7B SFT+GRPO selector that receives diagnoses, heuristic top-30 candidates, retrieval evidence, and medication indications
from DailyMed~\cite{dailymed} and supplementary
product information.
These indications are supporting references,
not clinical guidelines or safety rules.

SFT and SFT+GRPO output reasoning and medications
in JSON format. A Qwen3.8-27B teacher~\cite{qwen38} generates
SFT reasoning from evidence and recorded medications,
with medication targets restricted to recorded
prescriptions within the candidate set.
SFT and GRPO~\cite{grpo} use separate,
patient-disjoint cohorts of 950 training and
50 validation admissions each.
Training evidence is generated using Qwen3.5 planners~\cite{qwen35}
with configurations different from evaluation,
but the same heuristic top-30 selection.
SFT uses NF4 QLoRA~\cite{qlora} for two epochs.
GRPO continues for one epoch with eight responses
per input. The reward balances medication precision and
recall with output penalties.

\subsection{Results}

\begin{table}[tb]
\centering
\small
\caption{Medication selection on MIMIC-IV.
All LLMs use Qwen3; Size denotes selector size.
In the Evidence column, CHARMED denotes evidence
from its default planner; CHARMED (4B) uses
a 4B planner.
Trained indicates task-specific parameter updates.
Native denotes each method's original medication
selection procedure.
P/R: precision/recall; Parsed: output parsing and validation success rate.}
\label{tab:selector}
\setlength{\tabcolsep}{3pt}
\begin{tabular}{llccrrrr}
\toprule
Evidence & Selector & Size & Trained & F1 & P & R & Parsed\\
\midrule
\multicolumn{8}{l}{\textit{Selector baselines}}\\
CHARMED & Classifier & 1.7B & O
& .48954 & \textbf{.52328} & .50968 & --\\
& 0-shot & 1.7B & X
& .21250 & .31142 & .22415 & 91.2\%\\
& 2-shot & 1.7B & X
& .26191 & .35651 & .26506 & 79.5\%\\
& 0-shot & 8B & X
& .37810 & .37627 & .47051 & 99.5\%\\
& 2-shot & 8B & X
& .42160 & .38499 & .58152 & 99.9\%\\
\midrule
\multicolumn{8}{l}{\textit{Train-free external pipelines}}\\
PACE-RAG~\cite{pacerag} & Native & 1.7B & X
& .32097 & .37730 & .31973 & 96.9\%\\
TreatRAG~\cite{treatrag} & Native (reimpl.) & 1.7B & X
& .32852 & .44524 & .28744 & 99.2\%\\
ARMED~\cite{armed} & Native & 1.7B & X
& .42660 & .45560 & .50933 & 99.9\%\\
\midrule
\multicolumn{8}{l}{\textit{Post-trained selectors}}\\
ARMED~\cite{armed} & SFT+GRPO & 1.7B & O
& .48913 & .41989 & .69525 & 100\%\\
Deterministic & SFT+GRPO & 1.7B & O
& .48209 & .41549 & .68146 & 100\%\\
1.7B Minimal & SFT+GRPO & 1.7B & O
& .48505 & .42829 & .66658 & 100\%\\
1.7B Recovery & SFT+GRPO & 1.7B & O
& .48535 & .41807 & .68790 & 100\%\\
CHARMED & SFT & 1.7B & O
& .44649 & .36661 & .68514 & 99.9\%\\
CHARMED & SFT+GRPO & 1.7B & O
& .49312 & .42390 & .69868 & 100\%\\
CHARMED (4B) & SFT+GRPO & 1.7B & O
& \textbf{.49783} & .42607 & \textbf{.70933} & 100\%\\
\bottomrule
\end{tabular}
\end{table}

Table~\ref{tab:selector} reports medication selection
results on MIMIC-IV.
Classifier uses Qwen3-1.7B with a classification
head trained via NF4 QLoRA to score all medication
classes in a single forward pass, selecting
those above a validation-selected threshold.
It uses pooled SFT and GRPO splits, with
model selection on validation data. 
Zero-shot and two-shot prompting use base models
without task-specific training, with two-shot
examples fixed and drawn from the SFT training split.
We evaluate PACE-RAG~\cite{pacerag} and
ARMED~\cite{armed} using author code, and
TreatRAG~\cite{treatrag} using a paper-based
reimplementation, all with Qwen3-1.7B and
our retrieval corpus.

\paragraph{Comparison with baselines.}
With evidence from CHARMED's planner,
SFT outperforms 1.7B zero-shot and two-shot prompting.
GRPO further improves F1 by 4.663 percentage points
(95\% CI [4.019, 5.278]), increasing both precision
and recall while selecting fewer medication classes.
This suggests that the gains reflect more selective use of retrieved candidates rather than the prediction of more medication classes.
SFT+GRPO also outperforms 8B two-shot prompting,
but its difference from the 1.7B classifier remains
inconclusive (95\% CI: [$-1.219$, 1.906] percentage
points), supporting post-training benefits without
establishing superiority over discriminative selection.

All three external pipelines outperform
Qwen3-1.7B zero-shot and two-shot selection using
evidence from CHARMED's planner,
with ARMED performing best.
CHARMED achieves higher F1 after training.
To compare retrieval strategies, we process ARMED
evidence through CHARMED's compression pipeline
and the same trained selector.
CHARMED's F1 advantage over ARMED remains
inconclusive (95\% CI [$-0.144$, 0.946]
percentage points).
Both adaptive retrieval approaches thus provide evidence that the same trained selector can use effectively.

\paragraph{Downstream effects of execution control.}
With identical top-30 input construction and
a fixed SFT+GRPO selector, strong improves F1
over minimal (95\% CI [0.00301, 0.01325])
and recovery-only (95\% CI [0.00449, 0.01114]).
Recovery-only trades higher recall for lower
precision without a clear F1 gain over minimal,
whereas strong's additional controls improve
final selection.
Deterministic planning offers competitive F1 and lower retrieval latency, but its highest recall before compression does not yield the best final selection performance.

\paragraph{Compression quality and efficiency.}
Using all evidence from CHARMED's planner without
truncation, the same GRPO selector takes
2.18 times as long under matched batching,
while F1 falls from 0.49312 to 0.45348
and JSON validity from 100\% to 96\%,
with negligible recall gain.
Thus, retaining more candidates increases
computational cost without improving selection.
Top-30 compression improves both F1 and efficiency
despite lower candidate recall.

\paragraph{Qualitative analysis of explanations.}
We conducted a qualitative review of selected saved SFT and GRPO explanations.
In one case, SFT used long-term anticoagulant
use to justify heparin described in the supplied
evidence as preventing catheter blockage.
GRPO distinguished this purpose from general
anticoagulant treatment and noted that the
listed diagnoses did not establish a need
for catheter-related use.
In this individual case, GRPO qualified the supplied evidence more precisely.
Such improvements were not consistent:
both models also linked hearing loss to
a glaucoma indication in another case,
despite higher medication-set F1 after GRPO.
These observations suggest that post-training
can refine how evidence is expressed, but
selection gains do not establish consistently
better-grounded explanations.

\section{Evaluation on MIMIC-III}
\label{sec:mimic3}

We evaluate transfer to MIMIC-III v1.4
EHRs~\cite{mimic3,mimic3data}, accessed through
PhysioNet under the same
data use requirements.
Following the MIMIC-IV protocol
(Section~\ref{sec:setup}), we use 1,000 admissions
from 940 patients and a patient-disjoint retrieval
corpus of 42,784 admissions from 33,385 patients.
Patient overlap with MIMIC-IV cannot be
verified using its regenerated
identifiers~\cite{mimic4}.

\begin{table}[tb]
\centering
\small
\caption{Retrieval and medication selection on MIMIC-III.
All LLMs use Qwen3-1.7B.
Selection uses heuristic top-30 evidence;
parentheses indicate the retrieval source.
Term.: error-terminated admissions;
P/R: precision/recall.}
\label{tab:m3}
\setlength{\tabcolsep}{4pt}
\begin{tabular}{lrrr}
\toprule
\multicolumn{4}{l}{\textit{A. Retrieval}}\\
Planner / Harness & Full-pool R & Top-30 R & Term.\\
\midrule
1.7B / Minimal & .93360 & .79192 & 348\\
1.7B / Strong & .95194 & \textbf{.81023} & 0\\
Deterministic & \textbf{.96046} & .80684 & 0\\
\midrule
\multicolumn{4}{l}{\textit{B. Medication selection}}\\
Selector (Evidence) & F1 & P & R\\
\midrule
1.7B classifier (Strong)& .45174 & \textbf{.48614} & .47834\\
SFT (Strong)& .45247 & .37209 & .68934\\
SFT+GRPO (ARMED~\cite{armed}) & .48942 & .41808 & .69529\\
SFT+GRPO (Deterministic) & .49427 & .42346 & .69855\\
SFT+GRPO (Minimal) & .49051 & .42393 & .68952\\
\midrule
CHARMED & \textbf{.49781} & .42455 & \textbf{.70667}\\
\bottomrule
\end{tabular}
\end{table}

Table~\ref{tab:m3} reports retrieval and selection
results; all trained models transfer from MIMIC-IV
without retraining or tuning.
Strong improves candidate recall over minimal
and eliminates 348 error terminations.
Deterministic planning achieves the highest recall before compression, while strong achieves numerically higher recall after heuristic top-30 selection.

With evidence from CHARMED's planner, SFT+GRPO improves F1
over SFT by 4.534 percentage points.
It also exceeds the transferred 1.7B classifier
by 4.607 percentage points.
On transfer to MIMIC-III, only two ground-truth
candidate occurrences fall outside the classifier's
label set, affecting mean F1 by at most 0.002
and thus not explaining this gap.
These results suggest better generalization
of SFT+GRPO to this cohort, despite its
inconclusive difference from the classifier
on MIMIC-IV.

Although the difference was inconclusive on MIMIC-IV,
CHARMED achieves 0.00839 higher F1 on MIMIC-III
(95\% CI [0.00239, 0.01446]) when ARMED's
retrieved evidence is processed using CHARMED's
compression pipeline and the same trained
SFT+GRPO selector.
CHARMED also outperforms the minimal-harness
configuration with the same selector
(95\% CI [0.00298, 0.01167]).
Deterministic planning remains competitive,
with an inconclusive F1 difference from CHARMED
(95\% CI [$-0.00043$, 0.00744]).

\section{Conclusion}\label{sec:conclusion}

CHARMED combines a small LLM planner with a
deterministic execution harness, heuristic top-30
compression, and an SFT+GRPO-trained small LLM
selector for medication recommendation.
Deterministic recovery improves retrieval reliability,
while strong's additional controls improve final
selection over recovery-only.
Compression reduces input and memory demands while improving selection. GRPO further improves the SFT-trained selector's precision and recall, producing more accurate medication predictions from retrieved evidence.
The competitiveness of deterministic planning
shows that effective agents need not delegate
every decision to an LLM.
System design should allocate responsibilities between models and rules according to model capabilities, resource constraints, and performance requirements.

This retrospective study reconstructs medication
classes recorded at ATC Level 3.
It does not assess doses, routes of administration,
drug interactions, contraindications, or clinical safety.
Future work will jointly coordinate retrieval, ranking,
and selection, and assess clinical appropriateness
and safety using additional hospital data and
expert evaluation.

\bibliographystyle{splncs04}
\bibliography{references}

\begin{thebibliography}{10}
\providecommand{\url}[1]{\texttt{#1}}
\providecommand{\urlprefix}{URL }
\providecommand{\doi}[1]{https://doi.org/#1}

\bibitem{harness}
Ben~Sghaier, O., Li, H., Adams, B., Hassan, A.E.: Don't blame the large
  language model: How agent harness evolution shapes coding agent quality.
  arXiv preprint arXiv:2607.03691v2  (2026)

\bibitem{armed}
Chung, K., Park, S.U., Lee, H., Park, J.: {ARMED}: Adaptive retrieval-augmented
  medication recommendation (2026), \url{https://arxiv.org/abs/2610.16440}

\bibitem{clinicaldeployment}
Dennst{\"a}dt, F., Hastings, J., Putora, P.M., Schmerder, M., Cihoric, N.:
  Implementing large language models in healthcare while balancing control,
  collaboration, costs and security. npj Digital Medicine  \textbf{8}, ~143
  (2025). \doi{10.1038/s41746-025-01476-7}

\bibitem{qlora}
Dettmers, T., Pagnoni, A., Holtzman, A., Zettlemoyer, L.: {QLoRA}: Efficient
  finetuning of quantized {LLMs}. In: Advances in Neural Information Processing
  Systems. vol.~36 (2023)

\bibitem{flame}
Fan, C., Gao, C., Shi, W., Gong, Y., Zhao, Z., Feng, F.: Fine-grained list-wise
  alignment for generative medication recommendation. In: Advances in Neural
  Information Processing Systems. vol.~38 (2025),
  \url{https://proceedings.neurips.cc/paper_files/paper/2025/hash/44a1f7e0a1fe7867f586b10739a0c26a-Abstract-Conference.html}

\bibitem{harnessdesign}
Fan, R.Z., et~al.: An empirical study of harness design for coding agents.
  arXiv preprint arXiv:2609.20804  (2026)

\bibitem{physionet2000}
Goldberger, A.L., et~al.: {PhysioBank}, {PhysioToolkit}, and {PhysioNet}:
  Components of a new research resource for complex physiologic signals.
  Circulation  \textbf{101}(23),  e215--e220 (2000).
  \doi{10.1161/01.CIR.101.23.e215}

\bibitem{pacerag}
Huh, C., Hwang, H., Shin, J.H., Jo, S., Park, J., Ye, J.C.: {PACE-RAG}:
  Patient-aware contextual and evidence-constrained {RAG} for clinical drug
  recommendation. arXiv preprint arXiv:2603.17356v3  (2026)

\bibitem{searchr1}
Jin, B., Zeng, H., Yue, Z., Yoon, J., Arik, S.O., Wang, D., Zamani, H., Han,
  J.: {Search-R1}: Training {LLMs} to reason and leverage search engines with
  reinforcement learning. In: Conference on Language Modeling (2025),
  \url{https://openreview.net/forum?id=Rwhi91ideu}

\bibitem{mimic3data}
Johnson, A., Pollard, T., Mark, R.: {MIMIC-III Clinical Database}. PhysioNet
  (2016). \doi{10.13026/C2XW26}, version 1.4

\bibitem{mimic3}
Johnson, A.E.W., et~al.: {MIMIC-III}, a freely accessible critical care
  database. Scientific Data  \textbf{3},  160035 (2016).
  \doi{10.1038/sdata.2016.35}

\bibitem{mimic4}
Johnson, A.E.W., et~al.: {MIMIC-IV}, a freely accessible electronic health
  record dataset. Scientific Data  \textbf{10}, ~1 (2023).
  \doi{10.1038/s41597-022-01899-x}

\bibitem{medirec}
Li, J., Yuan, H., Luo, L., Sun, Y., Wang, J., Lin, H.: {MediRec}: Enhancing
  chinese medication recommendation with explainable clinical reasoning. arXiv
  preprint arXiv:2510.21084v3  (2026), accepted by NLPCC 2026

\bibitem{treatrag}
Liu, C.C., Yao, H.R., Chang, D.C., Frieder, O.: {TreatRAG}: A framework for
  personalized treatment recommendation. In: Proceedings of the ACM Conference
  on Recommender Systems. pp. 690--695 (2025). \doi{10.1145/3705328.3748022}

\bibitem{lostmiddle}
Liu, N.F., et~al.: Lost in the middle: How language models use long contexts.
  Transactions of the Association for Computational Linguistics  \textbf{12},
  157--173 (2024). \doi{10.1162/tacl_a_00638}

\bibitem{qwen3}
{Qwen Team}: {Qwen3} technical report (2025),
  \url{https://arxiv.org/abs/2505.09388}

\bibitem{qwen35}
{Qwen Team}: {Qwen3.5}: Towards native multimodal agents.
  \url{https://qwen.ai/blog?id=qwen3.5} (Feb 2026)

\bibitem{qwen38}
{Qwen Team}: {Qwen3.8-27B} model card.
  \url{https://huggingface.co/Qwen/Qwen3.8-27B} (2026), accessed: 2026-11-09

\bibitem{allminilm}
{Sentence Transformers}: {all-MiniLM-L6-v2} model card.
  \url{https://huggingface.co/sentence-transformers/all-MiniLM-L6-v2},
  accessed: 2026-10-12

\bibitem{msmarco_crossencoder}
{Sentence Transformers}: {ms-marco-MiniLM-L6-v2} cross-encoder model card.
  \url{https://huggingface.co/cross-encoder/ms-marco-MiniLM-L6-v2}, accessed:
  2026-10-12

\bibitem{grpo}
Shao, Z., et~al.: {DeepSeekMath}: Pushing the limits of mathematical reasoning
  in open language models. arXiv preprint arXiv:2402.03300  (2024)

\bibitem{bioclinical}
Sounack, T., et~al.: {BioClinical ModernBERT}: A state-of-the-art long-context
  encoder for biomedical and clinical {NLP}. arXiv preprint arXiv:2506.10896
  (2025)

\bibitem{ircot}
Trivedi, H., Balasubramanian, N., Khot, T., Sabharwal, A.: Interleaving
  retrieval with chain-of-thought reasoning for knowledge-intensive multi-step
  questions. In: Proceedings of the 61st Annual Meeting of the Association for
  Computational Linguistics (Volume 1: Long Papers). pp. 10014--10037 (2023).
  \doi{10.18653/v1/2023.acl-long.557}

\bibitem{dailymed}
{U.S. National Library of Medicine}: {DailyMed}: Drug labeling information.
  \url{https://dailymed.nlm.nih.gov/}, accessed: 2026-10-14

\bibitem{rxclass}
{U.S. National Library of Medicine}: {RxClass}: Drug class browser.
  \url{https://lhncbc.nlm.nih.gov/RxNav/applications/RxClassIntro.html},
  accessed: 2026-10-12

\bibitem{rxnorm}
{U.S. National Library of Medicine}: {RxNorm}.
  \url{https://www.nlm.nih.gov/research/umls/rxnorm/index.html}, accessed:
  2026-10-12

\bibitem{saferx}
Wang, X., Wu, H., Tai, Z., Lyu, S., Lu, Q., Zhao, Z., Chi, J., Tian, J., Chang,
  X.W., Song, Z.: {SafeRx-Agent}: A knowledge-grounded multi-agent framework
  for safe and explainable medication recommendation. arXiv preprint
  arXiv:2605.29146  (2026)

\bibitem{modernbert}
Warner, B., et~al.: Smarter, better, faster, longer: A modern bidirectional
  encoder for fast, memory efficient, and long context finetuning and
  inference. arXiv preprint arXiv:2412.13663  (2024)

\bibitem{atc}
{World Health Organization}: Anatomical therapeutic chemical ({ATC})
  classification.
  \url{https://www.who.int/tools/atc-ddd-toolkit/atc-classification}, accessed:
  2026-10-12

\bibitem{sweagent}
Yang, J., et~al.: {SWE-agent}: Agent-computer interfaces enable automated
  software engineering. In: Advances in Neural Information Processing Systems.
  vol.~37 (2024). \doi{10.52202/079017-1601}

\end{thebibliography}
\end{document}